\pdfoutput=1
\documentclass{onethree}
\usepackage{enumitem,tikz}
\definecolor{querypanel}{RGB}{232,247,252}
\definecolor{queryblue}{HTML}{124F73}
\definecolor{queryroad}{HTML}{AD5220}
\definecolor{querylandmark}{HTML}{B5222C}
\definecolor{querygreen}{HTML}{286434}
\newcommand{\querytarget}{\textcolor{blue!75!black}{flat-roof building}}
\newcommand{\queryroad}{\textcolor{queryroad}{across the road}}
\newcommand{\querylandmark}{\textcolor{querylandmark}{Central House}}
\newcommand{\queryselection}{\textcolor{querygreen}{closest to the grass}}
\setlist[itemize]{leftmargin=1.6em,topsep=3pt,itemsep=3pt,parsep=0pt}
\definecolor{citygraspblue}{RGB}{225,239,250}
\hypersetup{
  pdftitle={CityGRASP: Agent-Driven Geo-Reasoning with Adaptive Spatial Programming for Open-Vocabulary Urban 3D Grounding},
  pdfauthor={Shuai Zhang, Qinghe Liu, Zhuoxiao Li, Jing Ou, Hongye Hou, Tongyan Hua, Dongli Wu, Yuan Liu, Wufan Zhao}
}
\title{CityGRASP: Agent-Driven Geo-Reasoning with\\
Adaptive Spatial Programming for\\
Open-Vocabulary Urban 3D Grounding}
\author{%
  \authorformat[1]{Shuai~Zhang}\quad
  \authorformat[3]{Qinghe~Liu}\quad
  \authorformat[1]{Zhuoxiao~Li}\quad
  \authorformat[1]{Jing~Ou}\quad
  \authorformat[1]{Hongye~Hou}\\[3pt]
  \authorformat[1]{Tongyan~Hua}\quad
  \authorformat[1]{Dongli~Wu}\quad
  \authorformat[2]{Yuan~Liu}\quad
  \authorformat[1*]{Wufan~Zhao}}
\affiliations{%
  \affiliationformat[1]{The Hong Kong University of Science and Technology (Guangzhou)}\\
  \affiliationformat[2]{The Hong Kong University of Science and Technology}\\
  \affiliationformat[3]{The Chinese University of Hong Kong, Shenzhen}}

\begin{document}
\maketitle
\begin{abstract}
Open-vocabulary city-scale 3D grounding localizes objects and regions described in natural language beyond a predefined set of categories.
The appropriate search region and geometric tests often become clear only after the system identifies landmarks and observes local geometry. Early filtering can therefore exclude the target.
We formulate city-scale grounding as adaptive spatial programming, in which search and geometric computation evolve together as evidence accumulates, and earlier decisions can be revised.
We present \textbf{CityGRASP}, an agent-driven geo-reasoning framework.
Starting from a query-guided memory of open-vocabulary entities, progressive scene--program co-planning adapts the search scope and the order of subproblems as the agent resolves contextual references.
Scene-conditioned geo-code synthesis composes point-cloud and geographic primitives into executable tests tailored to local geometry. The results guide subsequent planning.
Reversible grounding certification checks query requirements and competing hypotheses, tracks their dependencies, and restores excluded alternatives when the underlying evidence changes, reusing computations that remain valid.
On CityRefer, CityAnchor, and CitySTAR-3D, CityGRASP improves Acc@0.50 over CitySTAR by 2.29 to 17.73 percentage points across five settings.
\end{abstract}
\par\vfill\noindent
\begin{minipage}{\linewidth}
  \centering
  \begin{tikzpicture}
    \node[inner sep=0,outer sep=0,anchor=south west] (art) at (0,0)
      {\includegraphics[width=.93\linewidth]{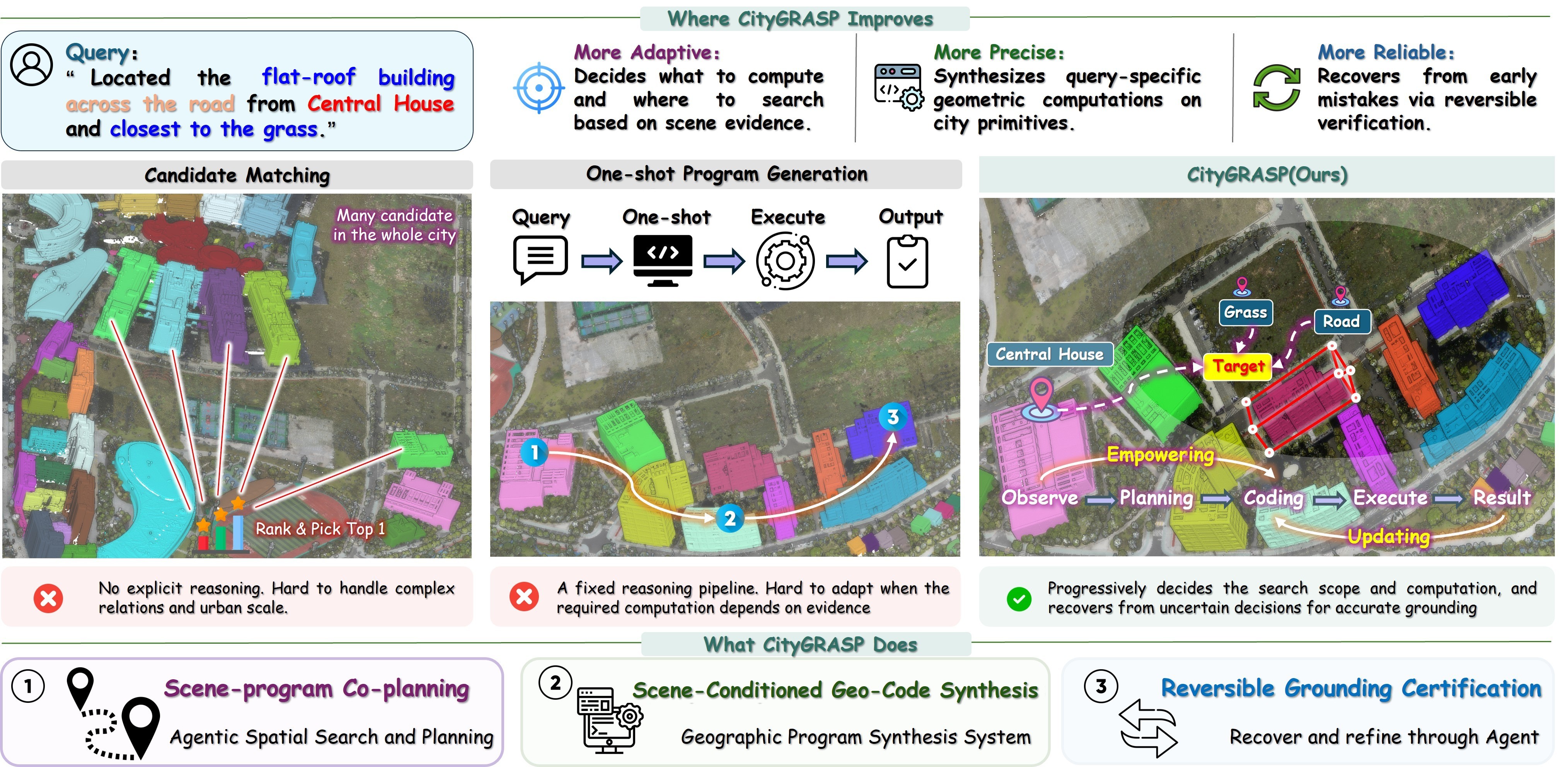}};
    \begin{scope}[x={(art.south east)},y={(art.north west)}]
      \fill[querypanel] (.038,.809) rectangle (.296,.916);
      \node[inner sep=0,anchor=west,align=left,font=\sffamily\bfseries\fontsize{7.2}{7.5}\selectfont]
        at (.042,.863) {``Locate the \querytarget\\
        \queryroad{} from \querylandmark\\
        and \queryselection.''};
    \end{scope}
  \end{tikzpicture}
  \captionsetup{hypcap=false}
  \captionof{figure}{CityGRASP adapts the search region and geometric tests as it gathers evidence. The agent can revisit excluded candidates as it resolves the landmark, road geometry, and distance to the grass.}
  \label{fig:teaser}
\end{minipage}
\clearpage

\section{Introduction}
\label{intro}

3D visual grounding localizes entities in a 3D scene from natural-language descriptions~\citep{chen2020scanrefer}.
Advances in 2D and indoor grounding~\citep{deng2021transvg,zhan2023rsvg,cao2024emergent,liu2026view,li2025seeground,huang2025viewsrd,liu2025reasongrounder}
have extended to urban point clouds~\citep{miyanishi2023cityrefer,li2025cityanchor},
where large candidate spaces, repeated structures, and spatially
dispersed contextual entities complicate localization.
Urban descriptions distinguish visually similar targets through landmarks and spatial relations spanning contextual entities. Consider the query in Figure~\ref{fig:teaser}, \textit{``Locate the flat-roof building across the road from Central House and closest to the grass.''} Resolving the landmark determines where to search, while inspecting the nearby road determines how to evaluate the spatial relation. Both decisions depend on contextual evidence that may initially be unavailable.

CityRefer~\citep{miyanishi2023cityrefer} incorporates geographic context into candidate matching, while CityAnchor~\citep{li2025cityanchor} narrows search through coarse-to-fine localization. Programmatic approaches make spatial constraints executable~\citep{yuan2024visual,yuan2024solving}. LaSP~\citep{mi2025language} generates relation encoders before grounding, and GeoProg3D~\citep{yasuki2025geoprog3d} composes geographic APIs into city-scale reasoning programs. CitySTAR~\citep{zhang2026citystar} organizes urban grounding through tool-derived evidence, paired-hypergraph topology reasoning, and candidate-centered visual verification. These advances establish the value of executable spatial reasoning and cross-modal verification.
A remaining challenge is to coordinate changes in search scope,
geometric computation, and earlier decisions as new evidence
becomes available.
Scoring or verifying retained candidates alone cannot recover
a previously excluded target.

Our key insight is that spatial search and geometric computation should evolve together with execution evidence, while decisions based on uncertain evidence remain recoverable. In this example, an ambiguous landmark leaves the search region unresolved, and a road bend changes the local geometry needed to evaluate the across-road relation. Committing to either interpretation too early can propagate errors into later filtering. We formulate urban grounding as \textbf{adaptive spatial programming}: the system progressively constructs the grounding program by alternating among evidence acquisition, subproblem selection, and scene-conditioned computation. Dependency tracking identifies earlier decisions requiring revision
and enables reuse of valid preceding computations during recovery.

We instantiate this formulation in \textbf{CityGRASP}, using query-guided open-vocabulary perception to initialize an updatable entity memory. First, \textbf{progressive scene--program co-planning} jointly selects the next scope and subproblem, adapting search and reasoning order as references are resolved. Second, \textbf{scene-conditioned geo-code synthesis} composes low-level point-cloud and geographic primitives into executable computations, adapting relation evaluation to the observed local geometry.
Third, \textbf{reversible grounding certification} checks query
requirements and competing hypotheses while retaining uncertain
alternatives and evidence dependencies.
When evidence is revised, CityGRASP restores affected hypotheses
and reconstructs the corresponding reasoning sequence while reusing valid preceding computations.
Experiments on CityRefer, CityAnchor,
and CitySTAR-3D demonstrate consistent system-level accuracy gains
when distinguishing similar objects under complex spatial relations.
Controlled ablations on CityRefer support the proposed mechanisms;
full-restart comparisons quantify selective recovery's computational savings.

Our contributions are summarized as follows:
\begin{itemize}

\item We introduce \textbf{progressive scene--program co-planning} to jointly select search scopes and grounding subproblems using intermediate execution evidence, adapting spatial search and reasoning order as contextual references are resolved.

\item We propose \textbf{scene-conditioned geo-code synthesis} to compose low-level primitives into executable computations tailored to query constraints and local geometry, using execution results to guide subsequent planning and evidence acquisition.

\item We develop \textbf{reversible grounding certification}
to check query requirements and competing hypotheses, track
evidence dependencies, and restore previously excluded alternatives
after evidence revision while reusing valid preceding computations.
\end{itemize}

\section{Related Work}
\label{RW}

\textbf{Open-vocabulary 3D grounding and scene understanding.}
Semantic generalization and spatial search address distinct requirements in 3D grounding. Indoor benchmarks~\citep{chen2020scanrefer,achlioptas2020referit3d} have driven contextual reasoning~\citep{roh2022languagerefer,yang2023exploiting,gu2024conceptgraphs,liu2026view,liu2025reasongrounder} and multi-view modeling~\citep{huang2022multi,yang2021sat,zhang2024agent3d,huang2025viewsrd}. Foundation models extend language-conditioned 3D understanding~\citep{hong20233d,chen2024ll3da,fu2024scene,yin2023lamm,tang2024minigpt,li20243dmit}, while zero-shot approaches reduce task-specific supervision through open-vocabulary perception and visual reasoning~\citep{yang2024llm,xu2024vlm,li2025seeground,zhang2026uniground,drozdov2026z3d,tan2026uz3dvg}. Broader semantic coverage, however, does not determine where to search when contextual landmarks remain unresolved. CityGRASP jointly resolves references and selects regions and contextual entities from intermediate evidence.

\textbf{Programmatic and agentic 3D grounding.}
Executable methods differ in when and how they define spatial computations. ZSVG3D~\citep{yuan2024visual} composes predefined modules. CSVG~\citep{yuan2024solving} jointly solves target--anchor constraints. LaSP~\citep{mi2025language} generates and optimizes relation encoders before grounding. Agents gather tool and visual-inspection evidence~\citep{yang2024llm,wang2026think,huynh2026agentgrounder}. SPAZER~\citep{jin2026spazer} combines anchor-guided screening and joint 3D--2D decisions. PruneGround~\citep{cao2026pruneground} reduces irrelevant regions. These methods enable explicit reasoning and candidate reduction, yet reference resolution can change the required geometric computation.
CityGRASP interleaves subproblem planning and scene-conditioned code synthesis from low-level primitives, both guided by observed geometry.
SATURN~\citep{kamali2026saturn} composes soft spatial predicates via symbolic execution, preserving uncertainty in multi-hop reasoning.
CityGRASP revises search decisions using empirical intervals for acceptance and recorded dependencies to revoke exclusions and branch closures as evidence changes.

\textbf{City-scale 3D grounding and geographic reasoning.}
Urban grounding must combine spatial search with reasoning over extensive, heterogeneous scenes~\citep{chen2019touchdown,kolmet2022text2pos}. CityRefer~\citep{miyanishi2023cityrefer} incorporates geographic context, CityAnchor~\citep{li2025cityanchor} narrows search through coarse-to-fine localization, and 3EED~\citep{li20253eed} integrates heterogeneous RGB--LiDAR observations. Urban vision-language models further support scene understanding~\citep{chen2024chat3d,sun2025city,chen2026spatialllm,chen20263dcity}. GeoProg3D~\citep{yasuki2025geoprog3d} generates Python programs composing provided geographic APIs for region selection and measurement over georeferenced 3D Gaussian language fields. CitySTAR~\citep{zhang2026citystar} combines CodeLLM-driven evidence acquisition, paired-hypergraph topology reasoning, and reflective cross-modal verification. When early filtering excludes the target, however, verification restricted to retained candidates cannot recover it. CityGRASP preserves deferred hypotheses and evidence dependencies to restore alternatives and selectively recompute affected decisions.

\section{Method}
\label{sec:method}

\subsection{Overview}
\label{sec:overview}

\textbf{Problem definition.}
Given a city-scale scene $\mathcal S$, comprising a point cloud
and available geographic metadata, and a natural-language
query $q$, we predict the referred entity's axis-aligned 3D box:
\begin{equation}
    \hat B_q=\mathcal G(\mathcal S,q),
    \qquad
    \hat B_q=(\hat{\mathbf c},\hat{\mathbf s})
    \in\mathbb R^3\times\mathbb R_{>0}^3,
    \label{eq:grounding_task}
\end{equation}
where $\hat{\mathbf c}$ and $\hat{\mathbf s}$ denote its center
and side lengths. Geographic metadata supplies contextual information for named
landmarks and roads. The agent has no access to ground-truth target identities or evaluation feedback during inference.

\begin{figure}[!htbp]
    \centering
    \begin{tikzpicture}
      \node[inner sep=0,outer sep=0,anchor=south west] (art) at (0,0)
        {\includegraphics[width=\linewidth]{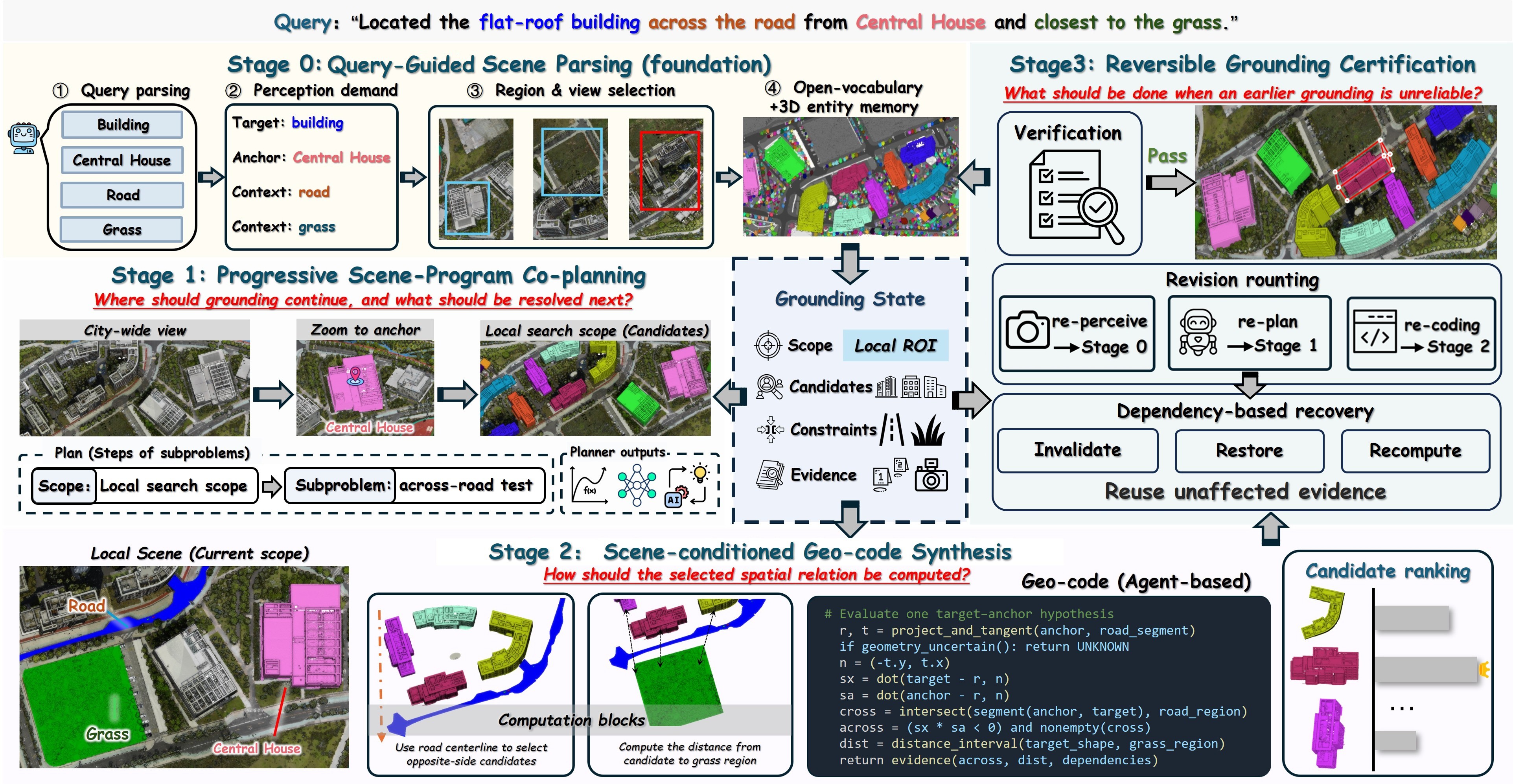}};
      \begin{scope}[x={(art.south east)},y={(art.north west)}]
        \fill[black!3] (0,.948) rectangle (1,1);
        \node[inner sep=0,font=\sffamily\bfseries\fontsize{7.7}{9}\selectfont]
          at (.5,.974) {\textcolor{queryblue}{Query:} ``Locate the \querytarget{} \queryroad{} from \querylandmark{} and \queryselection.''};
      \end{scope}
    \end{tikzpicture}
    \caption{
    \textbf{Overview of CityGRASP.} The framework constructs query-relevant entities, co-plans scopes and subproblems, and synthesizes scene-conditioned geo-code for spatial reasoning. Reversible certification verifies grounding evidence and guides revision and recovery.
    }
    \label{fig:citygrasp}
\end{figure}

\textbf{Framework.}
Figure~\ref{fig:citygrasp} presents four interacting stages.
Query-guided parsing first constructs entity memory from the scene.
The agent then selects where to search and which spatial requirement
to evaluate, and writes geometric code to test candidate entities.
Execution results guide the next observation or computation.
Certification checks the resulting evidence and directs revision.
If a reference changes, recorded dependencies identify which
computations and candidate exclusions must be reconsidered.

\textbf{Guiding example.}
Figure~\ref{fig:recovery_example} follows a query for a building
at the end of City Road, along Burleigh Street, and opposite Primark.
The agent resolves contextual references to guide search
(Section~\ref{sec:coplanning}), constructs geometric tests
(Section~\ref{sec:geocode}), and revises affected computations
when verification identifies an incorrect reference
(Section~\ref{sec:certification}).
Section~\ref{sec:efficiency} traces the recovery step by step.

\subsection{Stage 0: Query-Guided Open-Vocabulary Scene Parsing}
\label{sec:scene_parsing}

We parse $q$ into
$\mathcal Q_q=(c_q,\mathcal T_q,\mathcal H_q,\mathcal R_q)$:
the target concept, entity-bound attributes, contextual references,
and spatial requirements, preserving reference frames and
selection domains.
Query-guided masks from bird's-eye and oblique views are lifted
through point-ID buffers and merged into entity memory
$\mathcal M_0=\{o_i\}$, storing geometry, boxes, semantic
observations, and geographic context.
Further observations add missing entities or revise existing
representations.
A hypothesis $h=(i,\mathbf b)$ pairs target entity $i$ with
reference bindings $\mathbf b$.
Alternative bindings retain separate evidence.
Observations, geometry, and bindings are versioned to support
dependency tracking and recovery.

\subsection{Stage 1: Progressive Scene--Program Co-Planning}
\label{sec:coplanning}

The agent decides where to search and which query requirement
to resolve next. In Figure~\ref{fig:recovery_example}, the named
roads and the current Primark reference provide context for these
decisions.
The state
$\mathcal Z_t=(\mathcal M_t,\Omega_t,\mathcal C_t,\mathcal D_t,
\mathcal F_t,\mathcal U_t,\mathcal E_t)$ stores
the entity memory, current scope, active hypotheses, deferred hypotheses, unexplored branches, unresolved requirements, and valid evidence, respectively.
The LLM selects
\begin{equation}
    \mathbf p_t=\Phi(\mathcal Q_q,\mathcal Z_t)
    =(\Omega_t^{\mathrm{next}},g_t,
      \mathcal H_t^{\mathrm{req}},\sigma_t),
    \label{eq:scene_program_coplanning}
\end{equation}
specifying the next scope, subproblem, required references, and contract $\sigma_t$.
The contract specifies the types of the inputs and measurements and distinguishes candidate targets from contextual entities. Across-road evaluation maps target/reference geometry and
a road section to signed lateral offsets and road-intersection evidence.
Unresolved requirements and execution evidence guide observations,
reference resolution, or Stage~2 computation. Resolving Central House
narrows the search region. If road geometry is missing, the agent requests an observation before evaluating the across-road relation. Deterministic checks validate the inputs and contracts. Missing inputs leave a requirement unresolved.

After execution, the agent updates the state before replanning. Narrowing the scope moves out-of-scope hypotheses to $\mathcal D_t$ without ruling them out. Unexplored scopes and bindings remain in $\mathcal F_t$. The agent closes a branch only when recorded evidence rules out all admissible targets in it. Recording the dependencies of each exclusion and closure allows the agent to restore hypotheses and reopen branches when that evidence changes.

\subsection{Stage 2: Scene-Conditioned Geo-Code Synthesis}
\label{sec:geocode}

The geo-coder composes typed geometry-retrieval, projection, direction-estimation,
distance, intersection, and set primitives $\mathcal B$ into
$P_t=\Psi(\mathbf p_t,\mathcal Z_t,\mathcal B)$ under contracts, local geometry,
bindings, and feedback, fetching dense geometry at runtime. Scene conditioning
selects geometric inputs, local frames, and primitive compositions within
the query contract; the meaning and support scale of each relation remain fixed.
In Figure~\ref{fig:recovery_example}, this stage constructs the
opposite-building test using candidate geometry and the current
Primark reference.
To evaluate an across-road relation, the program estimates the local road tangent $\mathbf v=(v_x,v_y)$ near the reference. Let $\mathbf n=(-v_y,v_x)$ be its planar normal, $\mathbf r$ a point on the road centerline, and $\mathbf x$ and $\mathbf a$ the target and reference positions. The program checks that the two positions lie on opposite sides of the centerline,
\[
  [ (\mathbf x-\mathbf r)^\top\mathbf n ]
  [ (\mathbf a-\mathbf r)^\top\mathbf n ] < 0,
\]
and that the segment $[\mathbf x,\mathbf a]$ intersects the road footprint.
The local frame follows the curvature of the selected road branch.

The executor checks syntax, permitted calls, geometry, and output types.
Errors trigger program repair. Missing or degenerate inputs leave the corresponding requirements unresolved.
For necessary non-selection constraints $j\in\mathcal J_q$ (concepts,
attributes, relations), the program records
\begin{equation}
    \xi_{j,t}(h)=
    \bigl(\rho_{j,t}(h),[\ell_{j,t}(h),u_{j,t}(h)],
    e_{j,t}(h),\kappa_{j,t}(h)\bigr),
    \label{eq:grounding_certificate}
\end{equation}
comprising normalized support, empirical bounds, measurements,
and dependencies.
Geometric support is $\rho_j=\operatorname{clip}(1/2+m_j/(2s_j),0,1)$
for signed satisfaction margin $m_j$ (e.g., $r-d$ for $d\leq r$) and fixed
relation-specific scale $s_j>0$. Repeated point subsampling without
replacement recomputes geometry with fixed programs/bindings;
$[\ell,u]$ spans support over subsamples plus nominal input. Selection
relations retain physical measurements and resampling intervals.
Visual support uses sigmoid-calibrated Yes--No log-probability differences,
fitted on labeled candidate--constraint pairs from test-disjoint development
scenes. The mean across prescribed views gives $\rho$, and the minimum and maximum define $[\ell,u]$. Unavailable evidence retains the interval $[0,1]$.
These empirical sensitivity intervals summarize support variation across prescribed geometric subsamples or visual views under the current computation; reference bindings are assessed separately. Calibration parameters,
subsampling settings, and relation scales are fixed before testing without
refitting. Dependencies record observations, geometry, bindings, program
versions, and input hypothesis sets.

\subsection{Stage 3: Reversible Grounding Certification}
\label{sec:certification}

Stage~3 verifies execution evidence to accept hypotheses or
direct revision. For
$0\leq\tau_{\mathrm{rej}}<0.5<\tau_{\mathrm{sup}}\leq1$,
constraint $j$ is supported if
$\ell_{j,t}(h)\geq\tau_{\mathrm{sup}}$, contradicted if
$u_{j,t}(h)\leq\tau_{\mathrm{rej}}$, and unresolved otherwise.
Qualification requires all $j\in\mathcal J_q$ supported under
consistent bindings. Acceptance additionally requires
$\mathcal F_t=\varnothing$: every represented branch is explored
or closed by evidence of no admissible target.
Scope restriction or missing evidence cannot justify closure.
Competitors $\mathcal P_t(\hat h_t)$ include active/deferred
hypotheses with other targets, excluding contradicted hypotheses
and, for selection queries, those reliably outside the comparison
domain. Unresolved alternatives remain eligible.
Rejecting one reference assignment does not eliminate other
assignments for the same target.

For non-selection queries, uniform weights
$w_j=1/|\mathcal J_q|$ define aggregate bounds
$\underline\Gamma_t(h)=\sum_jw_j\ell_{j,t}(h)$ and
$\overline\Gamma_t(h)=\sum_jw_ju_{j,t}(h)$.
After qualification and coverage checks, acceptance requires
the margin in Eq.~\eqref{eq:certification_margin}. For closest-object queries, the program instead applies the distance comparison in Eq.~\eqref{eq:selection_acceptance}.
\begin{align}
    \underline\Gamma_t(\hat h_t)
    -\max_{h\in\mathcal P_t(\hat h_t)}
      \overline\Gamma_t(h)
    &\geq\theta_{\mathrm{cert}},
    \label{eq:certification_margin}\\
    \overline d_t(\hat h_t)
    &<\min_{h\in\mathcal P_t(\hat h_t)}
      \underline d_t(h).
    \label{eq:selection_acceptance}
\end{align}
Here, $\theta_{\mathrm{cert}}>0$, and
$\underline d_t,\overline d_t$ bound distance.
Other selection operators use corresponding physical comparisons;
empty maxima/minima equal $-\infty$/$+\infty$.
Aggregate scores cannot compensate for unsupported constraints.
Certification evaluates generated candidates and represented search branches using the available empirical evidence.

If a check fails, the agent returns to Stage~0 for missing observations, Stage~1 for unresolved references or incomplete coverage, and Stage~2 for computational errors. Interval overlap prompts discriminating evidence
without changing relation or measurement semantics.
After input revision, dependencies locate the earliest invalid
block. CityGRASP retains corrected inputs and the valid prefix,
revokes suffix-supported exclusions and branch closures,
restores affected hypotheses, and reconstructs the suffix.
The retained prefix supplies reusable evidence, avoiding
recomputation of valid preceding steps.
Reopened branches return to the search frontier for further
exploration or evidence-based closure.
In Figure~\ref{fig:recovery_example}, correcting the Primark
binding invalidates the opposite-building evidence that excluded
candidate $B$. CityGRASP restores $B$ and reconstructs the affected
computation sequence while preserving the valid prefix.
Restored alternatives undergo the same checks; acceptance returns
the target entity's 3D box.

\section{Experiments}
\label{sec:experiments}

\textbf{Datasets.}
We evaluate on CityRefer~\citep{miyanishi2023cityrefer},
CityAnchor~\citep{li2025cityanchor}, and
CitySTAR-3D~\citep{zhang2026citystar}.
CityRefer covers four categories in SensatUrban;
CityAnchor covers nine in synthetic STPLS3D scenes.
Their Novel Objects (NO) and Novel Descriptions (ND) settings
evaluate unseen instances and new descriptions, respectively.
CitySTAR-3D evaluates open-vocabulary grounding through
1,286 text--object pairs across 15 semantic groups, including
specialized categories, extended regions, and multi-entity
spatial descriptions.

\textbf{Implementation details.}
CityGRASP uses four NVIDIA RTX 4090 GPUs with frozen
Qwen3.5-9B for planning and code synthesis and
Qwen3-VL-4B-Instruct for visual observations.
Decoding temperature is $0$.
Bird's-eye and oblique SAM~3~\citep{carion2025sam3} masks are lifted into 3D to initialize
entity memory, updated by subsequent observations.
We set $\tau_{\mathrm{sup}}=0.8$,
$\tau_{\mathrm{rej}}=0.2$, and
$\theta_{\mathrm{cert}}=0.05$, with uniform weights
$w_j=1/|\mathcal J_q|$ for necessary non-selection constraints.
Stage~0 uses 26 views. For each entity, we cache at most 2,048 points and evaluate the nominal geometry and 16 subsamples drawn without replacement. For $N\geq8$ cached points, each subsample retains $\max(8,\lceil0.8N\rceil)$ points. If fewer than eight points are available or a required sample fails, the constraint remains unresolved.
We fit the visual calibration on 168 candidate--constraint pairs from 71 objects in development scenes, with 84 positive and 84 negative pairs. The foundation models remain frozen.

\textbf{Baselines and metrics.}
We compare CityGRASP with InstanceRefer~\citep{yuan2021instancerefer}, 3DVG-Transformer~\citep{zhao20213dvg}, EDA~\citep{wu2023eda}, CityRefer~\citep{miyanishi2023cityrefer}, CityAnchor~\citep{li2025cityanchor}, and CitySTAR across all three benchmarks.
CitySTAR~\citep{zhang2026citystar} uses Qwen3.5-9B for reasoning
and Qwen3-VL-Reranker-8B for visual verification.
Both CitySTAR and CityGRASP use SAM~3-based candidate construction,
but their observation and reasoning pipelines differ.
Table~\ref{tab:results} therefore evaluates complete systems,
with gains reflecting both perception and reasoning.
Table~\ref{tab:grasp_ablation} examines component contributions
within CityGRASP using shared initial entities and fixed
backbone models.
Acc@0.25 and Acc@0.50 measure the percentage of queries for which the predicted and annotated 3D boxes have an IoU of at least 0.25 and 0.50, respectively.
Accuracy changes are expressed in percentage points; cost reductions
are relative percentages.
Section~\ref{sec:certification} governs prediction acceptance;
accuracy is measured against ground truth over the full evaluation set.

\subsection{Grounding Performance}
\label{sec:performance}

\begin{figure}[!htbp]
  \centering
  \includegraphics[width=\linewidth]{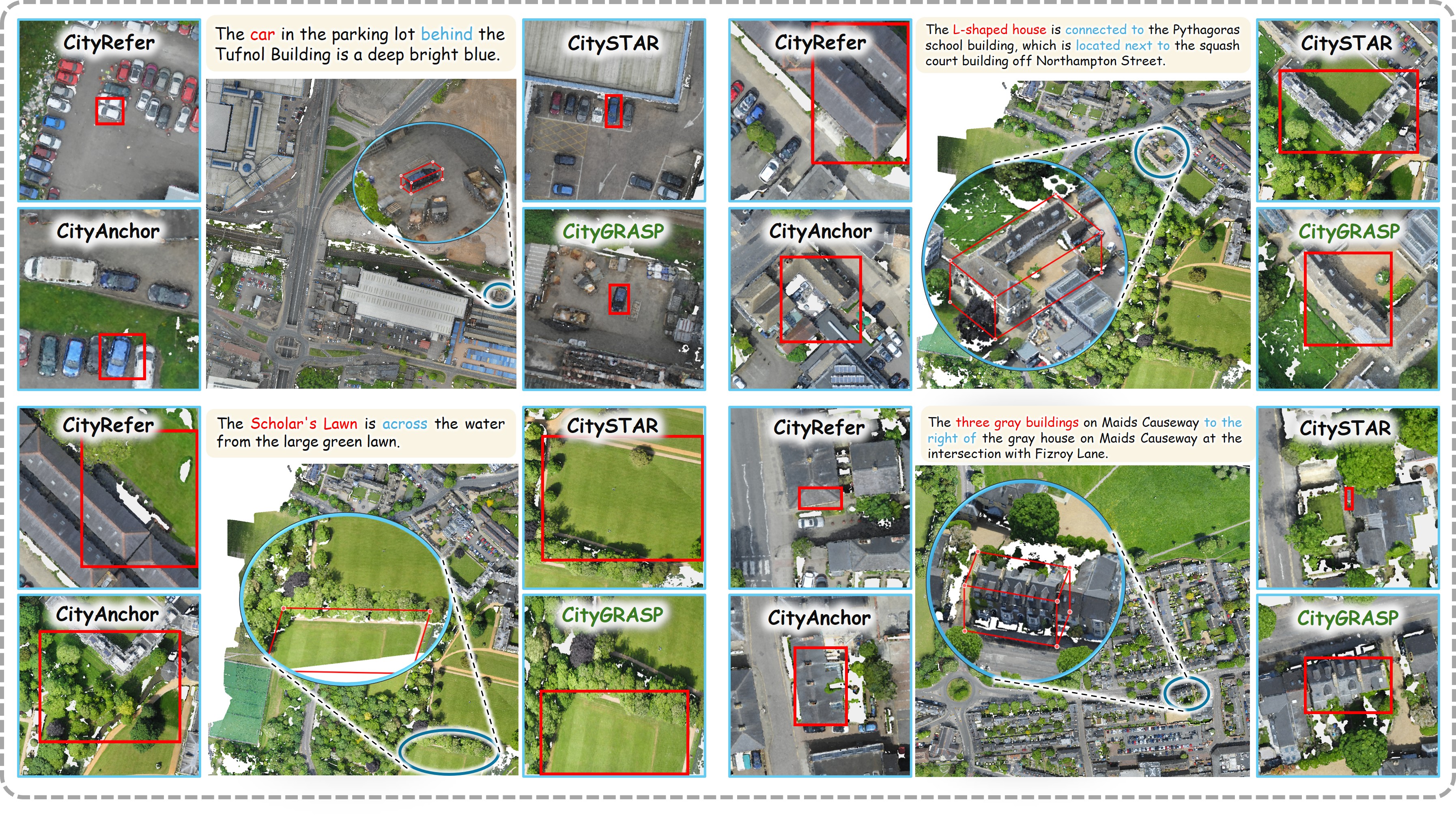}
  \caption{Qualitative grounding comparison on CityRefer.
  Compared with CityRefer, CityAnchor, and CitySTAR, CityGRASP better
  identifies targets by appearance, landmarks, and spatial relations.}
  \label{fig:cityrefer_qualitative}
\end{figure}

\begin{figure}[!htbp]
  \centering
  \includegraphics[width=.87\linewidth]{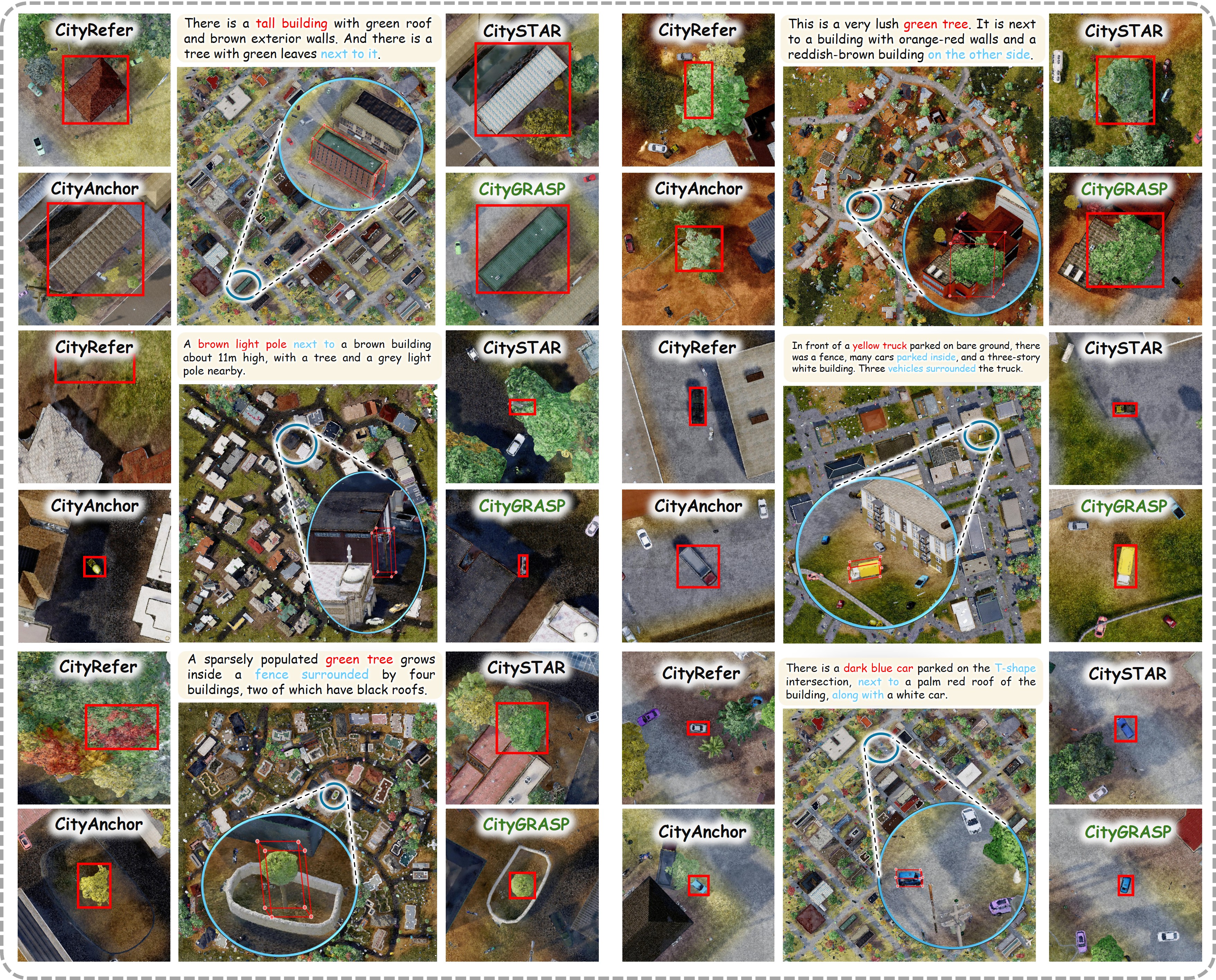}
  \caption{Qualitative grounding comparison on CityAnchor.
  CityGRASP better distinguishes visually similar objects using
  appearance and surrounding spatial context, reducing wrong-target predictions.}
  \label{fig:cityanchor_qualitative}
\end{figure}

Table~\ref{tab:results} shows that CityGRASP achieves the
highest accuracy across all five settings at both thresholds.
Compared with CitySTAR, Acc@0.50 improves by
$2.93/3.58$ percentage points on CityRefer NO/ND and
$2.29/5.22$ percentage points on CityAnchor NO/ND.
These gains demonstrate consistent improvements across
unseen instances and new descriptions in real and synthetic
urban scenes.
Figures~\ref{fig:cityrefer_qualitative}
and~\ref{fig:cityanchor_qualitative} illustrate how landmarks,
connectivity, and neighboring entities distinguish targets
with similar appearances.

\begin{table}[!htbp]
    \centering
    \caption{Quantitative comparison on CityRefer, CityAnchor, and CitySTAR-3D datasets.
    Accuracy is reported in \%.
    NO and ND denote Novel Objects and Novel Descriptions. Best results are in bold.
    Numbers for some baselines are taken from their original papers.}
    \label{tab:results}
    \scriptsize
    \setlength{\tabcolsep}{3pt}
    \renewcommand{\arraystretch}{1.08}
    \resizebox{\linewidth}{!}{%
    \begin{tabular}{lcccccccccc}
        \toprule
        \textbf{Method}
        & \multicolumn{2}{c}{\textbf{CityRefer-NO}}
        & \multicolumn{2}{c}{\textbf{CityRefer-ND}}
        & \multicolumn{2}{c}{\textbf{CityAnchor-NO}}
        & \multicolumn{2}{c}{\textbf{CityAnchor-ND}}
        & \multicolumn{2}{c}{\textbf{CitySTAR-3D}} \\
        \cmidrule(lr){2-3}
        \cmidrule(lr){4-5}
        \cmidrule(lr){6-7}
        \cmidrule(lr){8-9}
        \cmidrule(lr){10-11}
        & @0.25 & @0.50
        & @0.25 & @0.50
        & @0.25 & @0.50
        & @0.25 & @0.50
        & @0.25 & @0.50 \\
        \midrule
        InstanceRefer
        & 4.09 & 3.64 & 1.93 & 1.76
        & 1.58 & 1.35 & 3.04 & 2.31
        & 0.93 & 0.93 \\
        3DVG-Transformer
        & 7.73 & 5.69 & 9.64 & 8.12
        & 4.16 & 2.38 & 6.25 & 4.17
        & 0.39 & 0.16 \\
        EDA
        & 6.96 & 5.53 & 8.39 & 5.84
        & 5.15 & 3.09 & 7.14 & 4.29
        & 0.08 & 0.00 \\
        CityRefer
        & 8.34 & 7.47 & 5.07 & 3.49
        & 5.73 & 4.16 & 6.07 & 3.95
        & 2.26 & 1.87 \\
        CityAnchor
        & 50.69 & 46.86 & 53.17 & 50.37
        & 41.23 & 35.11 & 47.81 & 43.40
        & 22.40 & 20.61 \\
        \rowcolor{gray!12}
        CitySTAR
        & 72.54 & 71.68 & 82.67 & 80.68
        & 62.60 & 61.07 & 56.52 & 53.04
        & 56.84 & 55.75 \\
        \midrule
        \rowcolor{citygraspblue}
        \textbf{CityGRASP}
        & \textbf{75.82} & \textbf{74.61}
        & \textbf{86.06} & \textbf{84.26}
        & \textbf{64.89} & \textbf{63.36}
        & \textbf{61.74} & \textbf{58.26}
        & \textbf{73.72} & \textbf{73.48} \\
        \bottomrule
    \end{tabular}%
    }
\end{table}

\begin{figure}[!htbp]
  \centering
  \includegraphics[width=.87\linewidth]{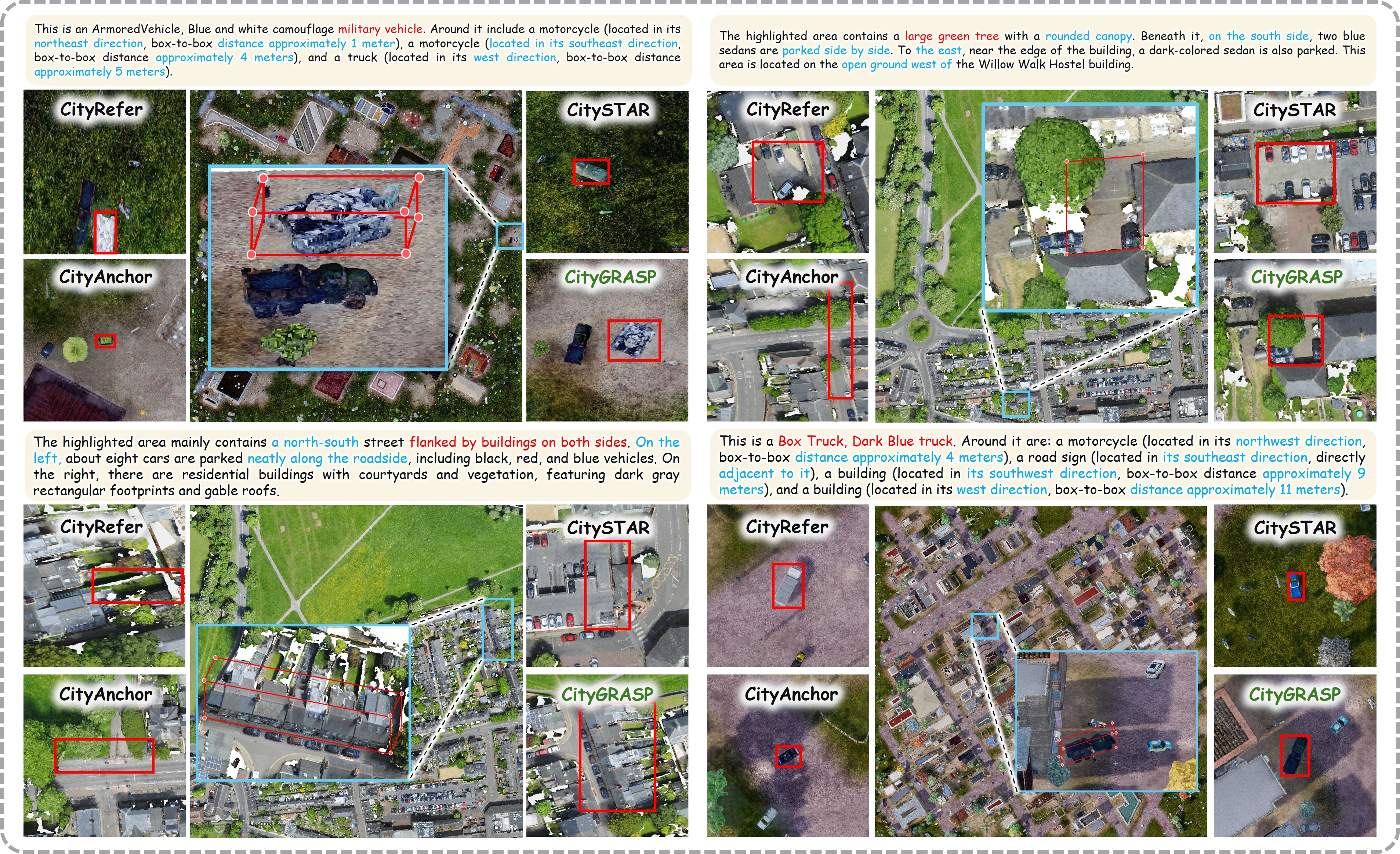}
  \caption{Qualitative grounding comparison on CitySTAR-3D.
  CityGRASP better localizes specialized objects and extended regions
  from detailed attributes and multi-entity spatial constraints.}
  \label{fig:citystar3d_qualitative}
\end{figure}

\FloatBarrier
On CitySTAR-3D, CityGRASP achieves its largest gains over CitySTAR, with improvements of
$16.88$ percentage points at Acc@0.25 and
$17.73$ percentage points at Acc@0.50. The corresponding accuracies are $73.72\%$ and $73.48\%$.
The $0.24$ percentage-point gap indicates that nearly all predictions meeting
the lower threshold also satisfy the stricter criterion;
these metrics jointly reflect entity selection and box
localization.
Figure~\ref{fig:citystar3d_qualitative} illustrates complementary
challenges.
For the armored vehicle and box truck, CityGRASP resolves
fine-grained appearance cues together with surrounding
directions and distances.
For the tree-centered region, it combines canopy, vehicle,
and building references to identify the specified area.
For the street-region query, its prediction covers the
described street and flanking buildings, whereas competing
predictions cover only a local fragment.
These cases illustrate successful grounding of individual
objects and extended regions under multiple contextual
constraints.

\FloatBarrier
\subsection{Ablation Study}
\label{sec:ablation}

Table~\ref{tab:grasp_ablation} evaluates component contributions
on CityRefer.
All decreases below refer to Acc@0.50 on NO/ND, respectively.
The complete-program variant generates an entire program before
each execution attempt while retaining program checks, final
verification, and recovery.
Its accuracy drops by $28.32/34.06$ percentage points.
This result supports conditioning program construction on intermediate execution evidence.
Fixing subproblem order causes larger losses
($16.23/16.53$ percentage points) than fixing scope schedules
($3.80/3.78$ percentage points), showing greater sensitivity to reasoning
order under these controls.
Freezing entity memory reduces accuracy by $4.83/4.78$ percentage points,
supporting continued observation as contextual and geometric
requirements emerge.

\begin{table}[!htbp]
    \centering
    \caption{Ablation of CityGRASP components on CityRefer.
    Grounding accuracy (\%) is reported for NO and ND.
    Parentheses show accuracy drops in percentage points from full CityGRASP.}
    \label{tab:grasp_ablation}
    \footnotesize
    \setlength{\tabcolsep}{3pt}
    \renewcommand{\arraystretch}{1.06}
    \setlength{\aboverulesep}{1pt}
    \setlength{\belowrulesep}{1pt}
    \resizebox{\linewidth}{!}{%
    \begin{tabular}{lcccc}
        \toprule
        \textbf{Variant}
        & \multicolumn{2}{c}{\textbf{CityRefer-NO}}
        & \multicolumn{2}{c}{\textbf{CityRefer-ND}} \\
        \cmidrule(lr){2-3}
        \cmidrule(lr){4-5}
        & \textbf{Acc@0.25} & \textbf{Acc@0.50}
        & \textbf{Acc@0.25} & \textbf{Acc@0.50} \\
        \midrule

        \rowcolor{gray!12}
        \multicolumn{5}{l}{
            \textit{Stage 0: Query-guided scene parsing}} \\
        w/o Entity Memory Updates
        & 71.33 ({\color{red}$\downarrow$}4.49)
        & 69.78 ({\color{red}$\downarrow$}4.83)
        & 81.87 ({\color{red}$\downarrow$}4.19)
        & 79.48 ({\color{red}$\downarrow$}4.78) \\
        \midrule

        \rowcolor{gray!12}
        \multicolumn{5}{l}{
            \textit{Stages 1--2: Progressive program construction}} \\
        w/o Progressive Synthesis
        & 46.98 ({\color{red}$\downarrow$}28.84)
        & 46.29 ({\color{red}$\downarrow$}28.32)
        & 52.79 ({\color{red}$\downarrow$}33.27)
        & 50.20 ({\color{red}$\downarrow$}34.06) \\
        \midrule

        \rowcolor{gray!12}
        \multicolumn{5}{l}{
            \textit{Stage 1: Scene--program co-planning}} \\
        w/o Adaptive Scope Selection
        & 72.37 ({\color{red}$\downarrow$}3.45)
        & 70.81 ({\color{red}$\downarrow$}3.80)
        & 82.87 ({\color{red}$\downarrow$}3.19)
        & 80.48 ({\color{red}$\downarrow$}3.78) \\
        w/o Adaptive Subproblem Ordering
        & 59.93 ({\color{red}$\downarrow$}15.89)
        & 58.38 ({\color{red}$\downarrow$}16.23)
        & 69.92 ({\color{red}$\downarrow$}16.14)
        & 67.73 ({\color{red}$\downarrow$}16.53) \\
        \midrule

        \rowcolor{gray!12}
        \multicolumn{5}{l}{
            \textit{Stage 2: Scene-conditioned geo-code synthesis}} \\
        w/o Geo-Code Synthesis
        & 68.74 ({\color{red}$\downarrow$}7.08)
        & 67.18 ({\color{red}$\downarrow$}7.43)
        & 79.28 ({\color{red}$\downarrow$}6.78)
        & 76.89 ({\color{red}$\downarrow$}7.37) \\
        w/o Scene Conditioning
        & 71.50 ({\color{red}$\downarrow$}4.32)
        & 69.78 ({\color{red}$\downarrow$}4.83)
        & 82.07 ({\color{red}$\downarrow$}3.99)
        & 79.68 ({\color{red}$\downarrow$}4.58) \\
        \midrule

        \rowcolor{gray!12}
        \multicolumn{5}{l}{
            \textit{Stage 3: Reversible grounding certification}} \\
        w/o Uncertainty-Aware Verification
        & 72.88 ({\color{red}$\downarrow$}2.94)
        & 71.33 ({\color{red}$\downarrow$}3.28)
        & 83.47 ({\color{red}$\downarrow$}2.59)
        & 81.08 ({\color{red}$\downarrow$}3.18) \\
        w/o Reversible Recovery
        & 72.19 ({\color{red}$\downarrow$}3.63)
        & 70.47 ({\color{red}$\downarrow$}4.14)
        & 82.67 ({\color{red}$\downarrow$}3.39)
        & 80.28 ({\color{red}$\downarrow$}3.98) \\
        \midrule

        \rowcolor{citygraspblue}
        \textbf{Full CityGRASP}
        & \textbf{75.82} & \textbf{74.61}
        & \textbf{86.06} & \textbf{84.26} \\
        \bottomrule
    \end{tabular}%
    }
\end{table}

Replacing generated geo-code with predefined relation
implementations reduces accuracy by $7.43/7.37$ percentage points.
Removing scene-specific evidence from generation and revision
causes losses of $4.83/4.58$ percentage points, despite retaining runtime
geometry access.
These controls support both generating computations and
conditioning their construction on the scene.
For example, across-road evaluation depends on the selected
road section and reference frame; access to geometry alone
does not determine the appropriate computation.

Replacing interval-aware verification with point-evidence
decisions reduces accuracy by $3.28/3.18$ percentage points, while retaining
query constraints, selection rules, coverage checks, and recovery.
Disabling verification-triggered revision and restoration causes losses of $4.14/3.98$ percentage points, with program checks and
verification retained.
These controls support uncertainty-aware decisions and verification-triggered revision, respectively.
Figure~\ref{fig:recovery_example} shows how revised reference evidence restores a previously excluded target for renewed verification.

\subsection{Efficiency and Recovery}
\label{sec:efficiency}

Table~\ref{tab:grasp_efficiency} reports accuracy and mean
per-query inference cost over 1,081 pooled CityRefer NO/ND queries.
Costs include failed attempts but exclude reusable scene
preprocessing; token counts include both inputs and outputs.
The CityGRASP variants use identical hardware and execution
settings.
Full Restart retains revised inputs but recomputes grounding;
Selective Recovery retains the valid prefix and reconstructs the
affected suffix.

Selective Recovery reduces runtime from 43.5 to 24.1 seconds,
model calls from 28.6 to 15.3, and tokens from 121k to 63k,
corresponding to reductions of $44.6\%$, $46.5\%$, and $47.9\%$.
Selective Recovery correctly grounds 855 queries, compared with 832 for Full Restart and 820 for CitySTAR. Its gain of 35 queries over CitySTAR corresponds to $3.24$ percentage points, at the cost of longer runtime, more model calls, and more tokens per query.

\begin{table}[!htbp]
    \centering
    \caption{Accuracy (\%) and per-query inference cost on CityRefer.
    Gains over CitySTAR (in parentheses) are computed from counts before rounding.
    Costs include failed attempts but exclude scene preprocessing.}
    \label{tab:grasp_efficiency}
    \footnotesize
    \setlength{\tabcolsep}{3pt}
    \renewcommand{\arraystretch}{1.05}
    \begin{tabularx}{\linewidth}{
        >{\raggedright\arraybackslash}X cccc}
        \toprule
        \textbf{Method}
        & \textbf{Acc@0.50}
        & \textbf{Time (s)}
        & \textbf{Model Calls}
        & \textbf{Tokens (k)} \\
        \midrule
        \rowcolor{gray!12}
        CitySTAR
        & 75.86 & 11.6 & 7.4 & 24 \\
        CityGRASP (Full Restart)
        & 76.97 ({\color{green!50!black}$\uparrow$}1.11)
        & 43.5 & 28.6 & 121 \\
        \rowcolor{citygraspblue}
        \textbf{CityGRASP (Selective Recovery)}
        & \textbf{79.09}
          ({\color{green!50!black}$\uparrow$}3.24)
        & 24.1 & 15.3 & 63 \\
        \bottomrule
    \end{tabularx}
\end{table}

\begin{figure}[!htbp]
    \centering
    \includegraphics[width=\linewidth]
        {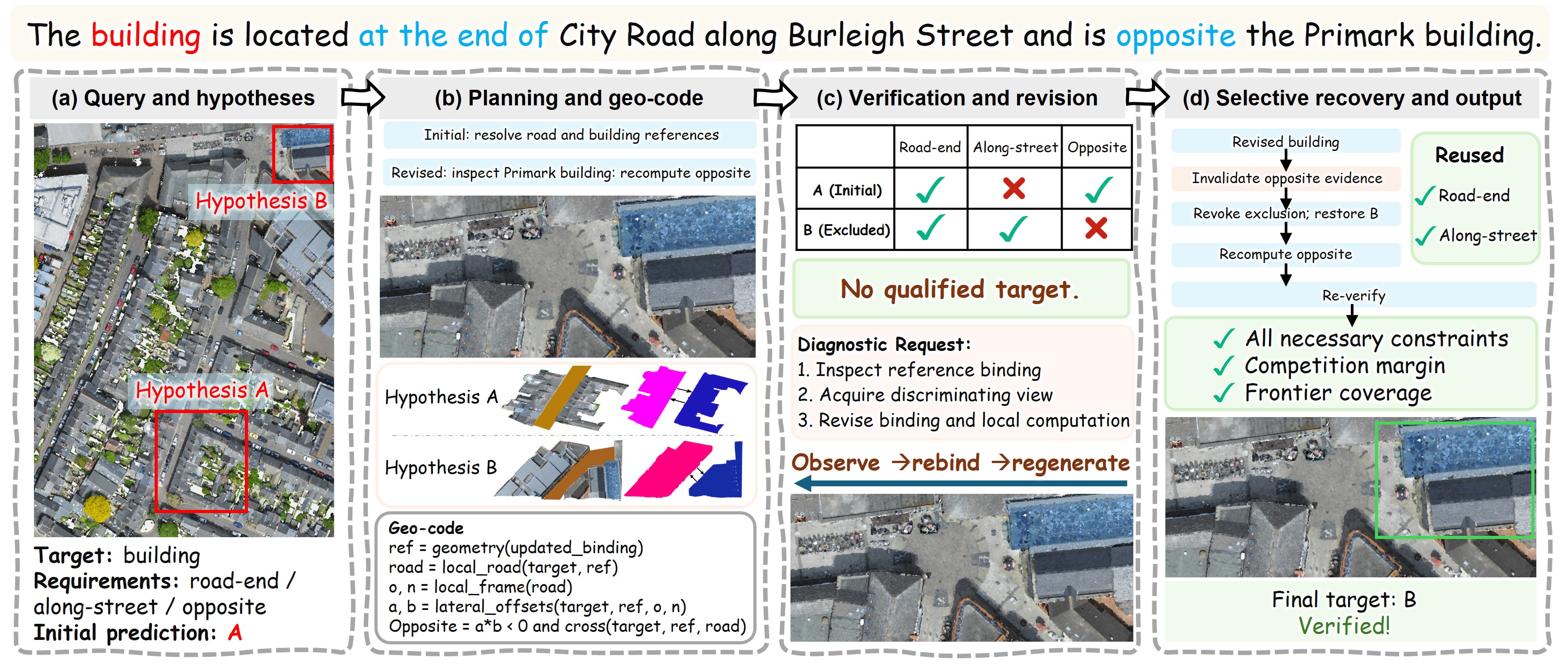}
    \caption{Selective recovery in CityGRASP.
    Revising the reference binding invalidates the spatial
    evidence used to exclude candidate $B$.
    CityGRASP restores $B$ and reconstructs the affected suffix
    while preserving the valid execution prefix, yielding
    a verified grounding result.}
    \label{fig:recovery_example}
\end{figure}

Figure~\ref{fig:recovery_example} shows how co-planning
(Section~\ref{sec:coplanning}), geo-code synthesis
(Section~\ref{sec:geocode}), and selective recovery
(Section~\ref{sec:certification}) interact in a real execution case
involving road-end, along-street, and opposite-building constraints.
The initial opposite-building computation relies on an incorrect
Primark binding and excludes candidate $B$.
Verification prompts reconsideration of this reference, and the
revised binding invalidates the evidence supporting the exclusion.
CityGRASP identifies the earliest affected computation, restores
$B$ to the comparison set, and reconstructs the affected suffix
while preserving the valid execution prefix.
The recomputed opposite-building evidence supports $B$, which
is then verified against the target concept, the remaining spatial
requirements, and competing hypotheses.
Candidate $B$ passes these checks and becomes the final target
under the revised reference binding, with valid preceding
computations reused throughout recovery.

\FloatBarrier
\subsection{Comparison with a General Coding Agent}
\label{sec:general_agent}

We compare CityGRASP with a general coding agent in the style of CodeAct~\citep{wang2024codeact}
using the same Qwen3.5-9B, Qwen3-VL-4B-Instruct, basic tools,
and initial scene information, including the
\texttt{vlm\_verify} primitive.
The baseline autonomously organizes search, Python execution,
and retries without following CityGRASP's state machine.
To address excessive exploration and limited visual evidence use,
we provide landmark-first guidance, local inspection of the
20 nearest candidates, and projected candidate observations.
We allow 16 outer model requests per query, with intermediate
prediction saving and bounded retries.
We evaluate all 1,081 CityRefer validation queries (579 NO and
502 ND). When the baseline exhausts its budget, we use its latest valid prediction and count a missing prediction as a failure.

\begin{table}[!htbp]
    \centering
    \caption{Comparison with a general coding agent on CityRefer.
    Accuracy is reported in \%; costs are means over all 1,081 queries.}
    \label{tab:grasp_general_agent}
    \footnotesize
    \setlength{\tabcolsep}{2.5pt}
    \renewcommand{\arraystretch}{1.08}
    \resizebox{\linewidth}{!}{%
    \begin{tabular}{lccccccc}
        \toprule
        \multirow{2}{*}{\textbf{Method}}
        & \multicolumn{2}{c}{\textbf{NO}}
        & \multicolumn{2}{c}{\textbf{ND}}
        & \multirow{2}{*}{\makecell{\textbf{Time/query}\\\textbf{(s)}}}
        & \multirow{2}{*}{\makecell{\textbf{Model}\\\textbf{calls/query}}}
        & \multirow{2}{*}{\makecell{\textbf{Tokens/query}\\\textbf{(k)}}} \\
        \cmidrule(lr){2-3}\cmidrule(lr){4-5}
        & \textbf{Acc@0.25} & \textbf{Acc@0.50}
        & \textbf{Acc@0.25} & \textbf{Acc@0.50}
        & & & \\
        \midrule
        General coding agent
        & 19.86 & 19.17 & 16.93 & 16.73
        & 121.5 & \textbf{14.7} & 64.0 \\
        \rowcolor{citygraspblue}
        \textbf{CityGRASP}
        & \textbf{75.82} & \textbf{74.61}
        & \textbf{86.06} & \textbf{84.26}
        & \textbf{24.1} & 15.3 & \textbf{63.0} \\
        \bottomrule
    \end{tabular}%
    }
\end{table}

Table~\ref{tab:grasp_general_agent} shows Acc@0.50 gains of
55.44/67.53 percentage points on NO/ND, with $80.2\%$ lower
runtime, similar model-call counts, and $1.6\%$ fewer tokens.
These gains highlight the value of coupling spatial search
with geometric program construction and evidence-dependent
recovery, beyond autonomous tool use alone.

\subsection{Visual Backbone Choice and Comparison}
\label{sec:visual_backbone}

CitySTAR uses Qwen3-VL-Reranker-8B for candidate scoring,
whereas CityGRASP uses Qwen3-VL-4B-Instruct for intermediate
visual queries during program execution.
We evaluate both visual backbones while fixing each method's
reasoning workflow, Qwen3.5-9B, candidate construction, and
scene inputs and preprocessing.
Table~\ref{tab:grasp_visual_backbone} reports results on the
same 1,081 queries and hardware. With the 4B model, CitySTAR applies a two-way softmax to the Yes/No logits and retains its topology fusion. With the 8B reranker, CityGRASP calibrates per-view relevance scores before computing the same multi-view mean and bounds.

\begin{table}[!htbp]
    \centering
    \caption{Visual-backbone comparison on CityRefer.
    Accuracy is Acc@0.50 (\%); time is measured per query.
    Bold rows denote additional configurations.}
    \label{tab:grasp_visual_backbone}
    \footnotesize
    \setlength{\tabcolsep}{3pt}
    \renewcommand{\arraystretch}{1.02}
    \begin{tabular*}{\linewidth}{
        @{\extracolsep{\fill}}llrrr@{}
    }
        \toprule
        \textbf{Method}
        & \textbf{Visual model}
        & \textbf{NO}
        & \textbf{ND}
        & \textbf{Time (s)} \\
        \midrule
        CitySTAR
        & Qwen3-VL-Reranker-8B
        & 71.68 & 80.68 & 11.6 \\
        \rowcolor{citygraspblue}
        \textbf{CityGRASP}
        & \textbf{Qwen3-VL-Reranker-8B}
        & \textbf{75.13} & \textbf{85.46} & \textbf{27.9} \\
        \midrule
        \rowcolor{gray!12}
        \textbf{CitySTAR}
        & \textbf{Qwen3-VL-4B-Instruct}
        & \textbf{66.84} & \textbf{71.31} & \textbf{9.69} \\
        CityGRASP
        & Qwen3-VL-4B-Instruct
        & 74.61 & 84.26 & 24.1 \\
        \bottomrule
    \end{tabular*}
\end{table}

CityGRASP outperforms CitySTAR under both shared backbones.
Switching CitySTAR from the 8B reranker to the 4B instruction model reduces pooled accuracy by
6.94 percentage points while saving $16.5\%$ runtime.
Switching CityGRASP from 4B to 8B increases accuracy by 0.83 percentage
points at $15.8\%$ higher runtime.
These results support our choice of the 4B model for CityGRASP when balancing accuracy and runtime.

\FloatBarrier

\section{Limitations and Conclusion}

\noindent\textbf{Limitations.}
CityGRASP relies on external perception for entity coverage and geometric quality, making occluded and sparsely observed regions challenging. Its empirical intervals characterize sampling and view sensitivity rather than semantic correctness. Experiments establish system-level gains on three benchmarks and component contributions on CityRefer; broader evaluation would clarify cross-dataset generalization and sensitivity to perception and verification settings. Selective recovery reuses valid computations, but complex queries or repeated verification failures require additional planning, evidence acquisition, and program revision, increasing token consumption.

\noindent\textbf{Conclusion.}
We presented CityGRASP, an agent-driven framework for open-vocabulary
city-scale 3D grounding through adaptive spatial programming.
Progressive scene--program co-planning adapts search scopes and
subproblems to execution evidence, while scene-conditioned geo-code
synthesis composes geometric primitives into computations tailored to
local geometry. Reversible grounding certification checks query
requirements and competing hypotheses, guiding revision and restoring
affected alternatives while preserving valid evidence. Together, these
mechanisms make the grounding procedure itself revisable as evidence
changes. This unifies adaptive search, geometric program synthesis,
and selective recovery within a single executable inference loop.
Experiments on
CityRefer, CityAnchor, and CitySTAR-3D demonstrate consistent accuracy
gains and effective target disambiguation in scenes with visually
similar objects and complex spatial relations.

\clearpage
\bibliographystyle{plainnat}
\bibliography{paper}
\end{document}